\documentclass[sigconf]{acmart}

\copyrightyear{2027}
\acmYear{2027}
\setcopyright{cc}
\setcctype{by}
\acmConference[KDD '27]{Proceedings of the 33rd ACM SIGKDD Conference on Knowledge Discovery and Data Mining V.1}{August 01--05, 2027}{San Jose, CA, USA}
\acmBooktitle{Proceedings of the 33rd ACM SIGKDD Conference on Knowledge Discovery and Data Mining V.1 (KDD '27), August 01--05, 2027, San Jose, CA, USA}
\acmDOI{10.1145/3862868.3871160}
\acmISBN{979-8-4007-3134-1/2027/08}

\usepackage{amsmath,amsfonts}
\usepackage{algorithmic}
\usepackage{algorithm}
\usepackage{array}
\usepackage{multirow}
\usepackage[caption=false,font=normalsize,labelfont=sf,textfont=sf]{subfig}
\usepackage{textcomp}
\usepackage{stfloats}
\usepackage{url}
\usepackage{verbatim}
\usepackage{graphicx}
\usepackage{amsthm}         
\usepackage{hyperref}       
\usepackage{xcolor}         
\usepackage{float}
\usepackage{bm}
\usepackage{stmaryrd}       
\usepackage{svg}            
\usepackage[table]{xcolor}

\newcommand{\Ours}[0]{FARM}
\newcommand{\Ourswo}[0]{FARM-v}
\newcommand{\dcom}[0]{\textsc{Dcom}}

\newcommand{\lead}[0]{\textsc{Lead}}

\newcommand{\pist}[0]{\textsc{Pist}}
\newcommand{\dro}[0]{\textsc{DRO}}
\newcommand{\fairdro}[0]{\textsc{FairDRO}}
\newcommand{\fmss}[0]{\textsc{FmSS}}

\makeatletter
\@ifundefined{KV@Gin@artifact}{\define@key{Gin}{artifact}[true]{}}{}
\makeatother

\begin{document}

\title{Fair Multi-Dimensional Classification}

\author{Teng Huang}
\affiliation{%
  \department{School of Computer Science and Engineering}
  \institution{Southeast University}
  \city{Nanjing 210096}
  \country{China}}
\affiliation{%
  \institution{Key Laboratory of Computer Network and Information Integration (Southeast University)}
  \city{Ministry of Education}
  \country{China}}
\email{tengh@seu.edu.cn}

\author{Min-Ling Zhang}\authornote{Corresponding author.}
\affiliation{%
  \department{School of Computer Science and Engineering}
  \institution{Southeast University}
  \city{Nanjing 210096}
  \country{China}}
\affiliation{%
  \institution{Key Laboratory of Computer Network and Information Integration (Southeast University)}
  \city{Ministry of Education}
  \country{China}}
\email{zhangml@seu.edu.cn}

\author{Jing Li}\authornotemark[2]
\affiliation{%
  \department{Centre for Frontier AI Research (CFAR) and Institute of Advanced Intelligence and Computing (IAIC)} 
  \institution{Agency for Science, Technology and Research (A*STAR)}
  \country{Singapore 138632}}
\email{j.lee9383@gmail.com}

\author{Bin-Bin Jia}
\affiliation{%
  \department{Department of Electronic Information}
  \institution{Lanzhou University of Technology}
  \city{Lanzhou 730050}
  \country{China}}
\email{jiabinbin@lut.edu.cn}

\author{Ivor W. Tsang}
\affiliation{%
  \department{Centre for Frontier AI Research (CFAR) and Institute of Advanced Intelligence and Computing (IAIC)} 
  \institution{Agency for Science, Technology and Research (A*STAR)}
  \country{Singapore 138632}}
\email{ivor\_tsang@a-star.edu.sg}



\begin{abstract}
Multi-dimensional classification (MDC) deals with predicting multiple class variables across heterogeneous class spaces simultaneously. While existing MDC research primarily focuses on improving average predictive accuracy, the performance disparity across different dimensions and classes remains unexplored. Such disparities are critical in high-stakes applications: in clinical decision support, high average accuracy can still conceal systematic failure on a high-risk class, leading to incorrect triage for affected patients.
In this paper, we study Fair Multi-Dimensional Classification as a new learning paradigm, focusing on two-fold fairness using worst-case criteria at both the class and dimension levels.
We propose {\Ours}, a novel approach that leverages structural semantic knowledge to enhance worst-case fairness. 
Specifically, {\Ours} represents each class as a prototype and refines it through cross-dimension dependencies, where the refinement strength is adaptively controlled by the reliability of local observations. This mechanism provides stable representations for underrepresented classes by incorporating knowledge from related dimensions.
Experiments on real-world datasets demonstrate that {\Ours} generally improves worst-case fairness at both levels while maintaining competitive predictive accuracy relative to state-of-the-art baselines.
\end{abstract}



\maketitle

\section{Introduction}
\begin{figure}[t]
  \centering
  \includegraphics[width=\columnwidth,trim=4bp 0bp 13bp 3bp,clip]{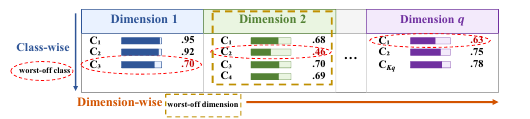}
  \caption{Illustration of class- and dimension-wise worst-case fairness in MDC.}
  \Description{Class-wise worst-off classes and a dimension-wise worst-off dimension.}
  \label{fig:twofold_fairness}
\end{figure}
Multi-dimensional classification (MDC) deals with predicting multiple class variables for a single instance simultaneously, where each variable belongs to a distinct and often heterogeneous class space. 
Such multi-dimensional prediction settings naturally occur in a wide range of real-world applications, including social science analysis~\cite{chinaf/JiaZ20}, computer vision~\cite{tip/SongLQSYSA18,ijautcomp/LianLTHN20,YiSHI/191304}, and text mining~\cite{titb/LertnatteeT04, bioinformatics/ShatkayPRW08,dis/SerafinoPCM15}.
In contrast to single-output prediction, MDC requires models to handle multiple semantic dimensions that differ substantially in their cardinality, learning difficulty, and semantic role.
For instance, in demographic profiling \cite{adult_2,chinaf/JiaZ20}, an individual’s profile is composed of dimensions like {\tt workclass}, {\tt marital status}, {\tt race}, and {\tt sex}. These dimensions not only possess different cardinalities but also exhibit underlying correlations that are crucial for accurate prediction.
In many real-world settings, these dimensions are jointly utilized by downstream systems, such that systematic failure on a particular dimension may render the overall prediction unreliable, even when the average performance appears satisfactory~\cite{nips/KoyejoNRD15,fdata/JannachA23}.
Beyond statistical validity, the fairness of MDC systems is increasingly a matter of algorithmic accountability. In high-stakes domains such as demographic profiling or medical diagnosis, reliable performance across all relevant dimensions is an important technical and societal concern~\cite{barocas2023fairness}, as failures in specific facets can lead to unreliable decisions.

\begin{figure}[t]
    \centering
    \includegraphics[width=0.9\columnwidth]{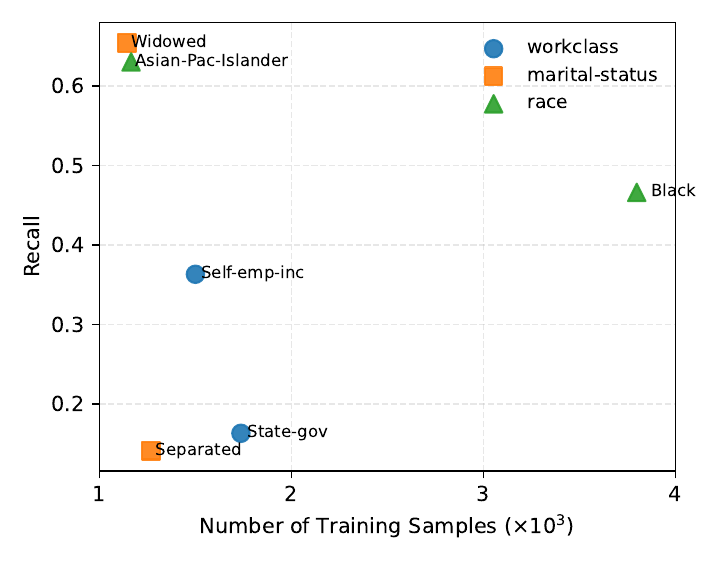}
    \caption{Relationship between class frequency and recall for {\Ours} on {\it Adult} (first fold).
    Each point corresponds to a class within a specific dimension.
    Recall does not exhibit a consistent monotonic relationship with the number of training samples, and the observed patterns vary across dimensions.}
    \Description{Complex class-level performance}
    \label{fig:adult_scatter}
\end{figure}

A fundamental challenge in MDC arises from the inherent heterogeneity across dimensions.
In demographic profiling, for instance, semantic dimensions often exhibit varying levels of structural complexity and learning difficulty.
Some dimensions, such as {\tt sex}, involve a small class space with relatively simple decision boundaries, whereas others like {\tt workclass} or {\tt marital-status} are characterized by larger class spaces and more complex semantic structures.
Importantly, the difficulty of these dimensions cannot be solely attributed to class frequency.
Figure~\ref{fig:adult_scatter} illustrates this on the {\it Adult} dataset~\cite{chinaf/JiaZ20}: within some dimensions, classes with fewer training samples achieve higher recall than more frequent classes.
On this fold, class frequency alone does not identify the lowest-recall class within each dimension.
Consequently, models optimized under a unified training objective tend to favor dimensions with simpler structures, while exhibiting inconsistent performance on more complex dimensions, particularly on their underrepresented classes.

These observations reveal a critical blind spot in current MDC research.
Traditional MDC optimization typically follows a utilitarian objective, maximizing aggregate accuracy at the cost of sacrificing underperforming dimensions or categories. 
However, following the Rawlsian Difference Principle and recent fairness research centered on worst-case performance~\cite{rawls2001justice,icml/LiuHCRKSLF21,nips/Wang0TO24}, system reliability should be judged by its worst-off components rather than average utility.
We argue that fairness in MDC is a multi-granular challenge that transcends simple global averages.
On the one hand, models should avoid systematically underperforming on specific dimensions, consistent with procedural fairness~\cite{colquitt2001dimensionality}.
On the other hand, substantial disparities may exist across classes within a dimension, calling for class-wise fairness~\cite{xu2021robust}.
It is worth noting that dimension-level difficulty and class-level worst-case behavior may interact in complex ways, such that the worst-off dimension does not necessarily coincide with the dimension associated with the global worst-off class.
(See the worst-dimension consistency analysis in Appendix~\ref{appd:WDconsistency}).
Consequently, evaluating MDC models solely based on average accuracy or macro-level metrics can be highly misleading.
A system may appear robust when averaged over dimensions, yet remain unreliable if it consistently fails on the worst-performing classes within the most challenging dimensions.
This realization motivates our pursuit of Fair MDC, a new learning paradigm that safeguards worst-case reliability at both the dimension and class levels. Figure~\ref{fig:twofold_fairness} illustrates these two nested worst-case perspectives.

Despite the practical importance of such two-fold fairness considerations, existing MDC approaches have largely overlooked this issue.
Prior research has primarily focused on modeling inter-dimensional dependencies, either implicitly by manipulating feature or class spaces \cite{ijautcomp/JiaZ22, icml/JiaZ21, isci/TangCWZL24}, or explicitly through structural priors, such as directed acyclic graphs \cite{ijar/BielzaLL11, air/Gil-BegueBL21, uai/NguyenYC23}, classifier chains \cite{ijcai/ZaragozaSMBL11,pr/ReadML14}, or pairwise interactions \cite{chinaf/JiaZ20,ijcai/HuangJZ24}.
The central objective of these methods is to maximize global predictive accuracy, a paradigm that inherently favors ``easier'' dimensions and majority classes. 
Consequently, these models tend to disproportionately allocate learning capacity to high-performing tasks to boost aggregate metrics, further marginalizing the challenging dimensions and classes that are critical for fairness.
Meanwhile, fairness-oriented learning methods, such as reweighting strategies~\cite{icml/HashimotoSNL18,nips/LahotiBCLPT0C20} or worst-case fairness objectives~\cite{icml/LiuHCRKSLF21,nips/Wang0TO24}, are typically developed under single-task or homogeneous multi-task settings.
When directly applied to MDC, these methods struggle to simultaneously address dimension-wise and class-wise disparities, 
as they treat each dimension independently and fail to exploit the structured semantic relationships across dimensions.
As a result, existing MDC and fairness approaches fall short in achieving robust two-fold fairness in realistic multi-dimensional classification scenarios.

To bridge this gap, we study Fair Multi-Dimensional Classification (Fair MDC) from a representation modeling perspective.
Under the MDC problem setting, fairness should be assessed jointly from both dimension-wise and class-wise perspectives.
Motivated by the observation that such two-fold unfairness often stems from heterogeneous supervision across dimensions, we propose a novel MDC approach named {\Ours} (i.e., {\it \textbf{FA}i\textbf{R} \textbf{M}dc}).
{\Ours} treats class prototypes as latent semantic references anchoring dimension-specific knowledge rather than serving as static decision rules.
By explicitly modeling interactions among prototypes across different dimensions, {\Ours} facilitates structured semantic support for underperforming dimensions and classes during training.
As a result, the model encourages more robust performance in MDC.

Our contributions are summarized as follows:
\begin{itemize}
    \item To the best of our knowledge, this paper makes the first attempt to formulate Rawlsian worst-case fairness jointly at the class and dimension levels for MDC. We formalize Fair MDC as a two-fold fairness problem that jointly considers dimension-wise and class-wise disparities, providing a rigorous definition of fairness that spans both interdimensional and intra-dimensional levels.
    \item We propose {\Ours}, which uses cross-dimension prototype interactions to model structured dependencies across heterogeneous dimensions and improve worst-case reliability.
    \item Experiments show that {\Ours} generally improves two-fold fairness over state-of-the-art MDC and fairness baselines while maintaining competitive overall performance.
\end{itemize}

The remainder of this paper is organized as follows. Section~\ref{sec:related} provides a concise review of related literature in MDC and fairness learning. 
The technical details of the proposed {\Ours} approach are presented in Section~\ref{sec:method}. Section~\ref{sec:experiment} reports extensive experimental results and comparative studies on multiple benchmark datasets. 
Finally, Section~\ref{sec:conclusion} concludes the paper.

\section{Related Work}\label{sec:related}
\subsection{Multi-Dimensional Classification}
Multi-dimensional classification (MDC) tackles learning problems with multiple heterogeneous yet correlated class spaces. 
The pivotal challenge lies in modeling inter-dimensional dependencies to enhance predictive robustness~\cite{Vici/jia24,fcs/GuJZ26}.
Early MDC methods rely on reformulating the task via explicit or implicit priors. 
Explicit approaches employ structural assumptions, such as directed acyclic graphs~\cite{ijar/BielzaLL11,air/Gil-BegueBL21,uai/NguyenYC23} or classifier chains~\cite{ijcai/ZaragozaSMBL11,pr/ReadML14} to characterize joint distributions. 
Implicit approaches instead map heterogeneous spaces into unified latent representations~\cite{ijon/MaC18,icml/JiaZ21,inffus/LiuZTL24} or augment features using local neighborhood structures~\cite{pr/JiaZ20} or attentional factorization machine technique~\cite{aaai/Wang000H020}.
To further cope with cross-dimension heterogeneity, recent work explores learning label-specific~\cite{pr/ZhangZYLLLW26} or dimension-specific representations~\cite{ijcai/HuangJZ24}, typically by identifying discriminative feature subsets tailored to individual labels or dimensions.
Related efforts such as {\dcom}~\cite{icml/00030Z25} attempt to decouple inter-dimensional interactions by introducing latent factors that induce partial conditional independence among class variables.
Collectively, these methods advance the modeling of inter-dimensional dependencies and representation heterogeneity in MDC.

Despite these advances, existing MDC methods primarily optimize aggregate utility, which can mask failures on difficult dimensions and classes. Worst-case reliability across these two levels remains largely underexplored.

\subsection{Worst-Case Fairness}
Guided by the Rawlsian fairness principle, a prominent line of research focuses on minimizing the risk of the ``worst-off'' groups to ensure equitable performance across subpopulations~\cite{diana2021minimax,icml/LiuHCRKSLF21,icml/MartinezBPRS21,nips/Wang0TO24}. 
This is typically achieved via Distributionally Robust Optimization ({\dro})~\cite{icml/HashimotoSNL18}, which up-weights high-loss instances to protect potentially underprivileged groups. 
Beyond simple reweighting, recent advancements ({\fairdro})~\cite{iclr/JungPCM23} unify reweighting and regularization by incorporating a well-justified group fairness metric into the training objective using a class-wise distributionally robust optimization ({\dro}) framework. Beyond optimization-based strategies, recent studies highlight the importance of representation modeling for fairness. Task-specialized representations can improve fairness with little loss in overall utility~\cite{SinigagliaSartorCecconSusto2025}, while prototype-based representations have been used to enforce independence between predictive and protected concepts~\cite{tucker2022prototype}. Together, these studies demonstrate the potential of representation learning for reconciling accuracy and fairness. These methods generally formulate fairness over input-side groups or protected concepts. They therefore do not directly address the nested disparities across MDC output dimensions and classes, nor do they exploit cross-dimension class dependencies for worst-case reliability.

\subsection{Fairness in Multi-Output Learning}
Fairness has also been studied in multi-task and multi-label learning. Multi-task fairness mainly considers group-fairness and accuracy trade-offs across jointly learned tasks~\cite{wang2021multitaskfairness}. Although each MDC dimension can be viewed as a task, general multi-task learning does not necessarily assume a joint class vector over heterogeneous class spaces or explicitly model dependencies among task outputs. Fair multi-label learning extends group-fairness criteria to multiple binary label indicators~\cite{liu2023simfair}, whereas MDC predicts multiple multiclass variables. Accordingly, Fair MDC jointly considers class-wise disparities within dimensions and dimension-wise disparities across dimensions.

\section{The {\Ours} Approach}\label{sec:method}
\subsection{Problem Setup} \label{sec:setup}
Formally speaking, let $\mathcal{X} = \mathbb{R}^d$ denote the $d$-dimensional feature space and $\mathcal{Y}=C_1\times C_2\times \dots\times C_q$ represent the output space, which is the Cartesian product of $q$ distinct class spaces.
Each class space $C_j=\{c_{1}^{(j)},c_{2}^{(j)},\dots,c_{K_j}^{(j)}\}$ contains $K_j$ possible labels characterizing the semantics of the $j$-th dimension~($1\le j\le q$). 
Given a training dataset $\mathcal{D} = \{(\bm x_i,\bm y_i)|1\le i\le m\}$, each example consists of a feature vector $\bm x_i=[x_{i1},x_{i2},\dots,x_{id}]^{\top} \in \mathcal{X}$ and a corresponding $q$-dimensional class vector $\bm y_i=[y_{i1},y_{i2},\dots,y_{iq}]^{\top}\in \mathcal{Y}$.
The objective of MDC is to learn a mapping function $f: \mathcal{X} \mapsto \mathcal{Y}$ from $\mathcal{D}$ that accurately predicts the class vector $f({\bm x}_{\ast})$ for an unseen instance $\bm x_{\ast}$.
Table~S1 of the Supplementary Material summarizes the notation.

While standard MDC focuses on optimizing overall predictive accuracy (e.g., {\it hamming score} (HS) and {\it exact match} (EM); see Section~\ref{sec:eva}), these metrics can obscure significant performance disparities across different dimensions and classes.
To address this, we define \emph{two-fold fairness} using a worst-case criterion at both the dimension and class levels.

\emph{Class-wise Fairness.}
Within each label dimension $C_j$, different classes may receive substantially different levels of predictive reliability. We therefore assess class-wise fairness using the worst-class recall, $\min_{k \in \{1,\dots,K_j\}} \mathrm{Rec}_{k}^{(j)}(f)$, which safeguards the least reliably predicted class within each dimension.

\emph{Dimension-wise Fairness.}
Class-wise disparities may further accumulate unevenly across different dimensions.
To capture this effect, we aggregate class-level performance within each dimension using balanced accuracy~\cite{icpr/BrodersenOSB10}, denoted as $BACC^{(j)}(f)$, which equally weights all classes. Dimension-wise fairness is then defined via a worst-case criterion over dimensions, i.e., $\min_{j \in \{1,\dots,q\}} BACC^{(j)}(f)$, prioritizing the worst-off semantic dimension and preventing systematic under-optimization of complex or sparsely supervised class spaces. Neither class- nor dimension-wise fairness in MDC relies on sensitive attributes or induces a feature-side partition of the dataset.

By combining dimension-wise and class-wise perspectives, two-fold fairness captures a key challenge in MDC: ensuring that no dimension is systematically under-optimized, while simultaneously preventing severe performance degradation on vulnerable classes within each dimension.



\begin{figure*}
    \centering
    \includegraphics[width=0.7\linewidth]{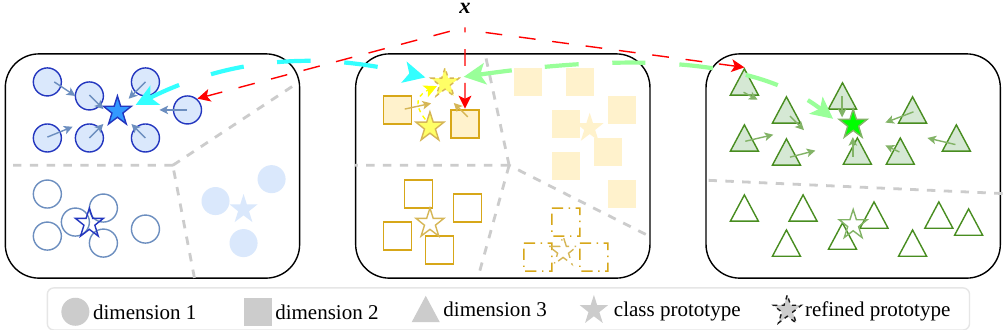}
    \caption{Key idea of {\Ours}.
    Each box represents a dimension with its own class space and decision boundaries.
    Shapes denote instances from different classes, while stars indicate class prototypes.
    Red dashed arrows highlight the correspondence of the same instance across different dimensions.
    Solid arrows from instances to prototypes indicate that instance embeddings are encouraged to align with their corresponding class prototypes.
    Colored dashed arrows depict cross-dimension prototypical refinement, where class prototypes in one dimension provide semantic guidance to refine prototypes in another dimension.}
    \Description{schematic diagram}
    \label{fig:keyidea}
\end{figure*}

\subsection{Overview}
Figure~\ref{fig:keyidea} illustrates the conceptual framework of {\Ours}.
To accommodate the heterogeneity of MDC, each dimension is equipped with class prototypes that serve as semantic references for representation learning. 
Within each dimension, instances are embedded and aligned with their corresponding prototypes, thereby structuring the representation space around class-level semantics.
The core innovation lies in the synergy between local alignment and global interaction: while instance embeddings remain dimension-specific to capture unique local features, their prototypes engage in cross-dimension refinement. 
As indicated by the colored dashed arrows, prototypes from different dimensions provide structured semantic guidance to one another by utilizing inter-dimensional dependencies.
Crucially, for classes with less reliable local prototypes, such as the challenging class in dimension 2, this mechanism incorporates semantic guidance from related classes in other dimensions to refine their prototypes.
By effectively bridging disparate class spaces through such collaborative refinement, {\Ours} bolsters the representation of challenging classes and ensures a more reliable foundation for the fairness-aware training objective presented below.

\subsection{Training Objective}\label{sec:trainobj}

{\Ours} is trained in an end-to-end manner with dimension-specific networks and a unified optimization objective.
For the $j$-th label dimension, a dedicated network $g_j(\cdot)$ is employed to extract dimension-specific representations.
Given an input instance $\bm{x}_i$, its embedding with respect to the $j$-th dimension is denoted as
\begin{equation}\label{eq:z_i}
\bm{z}_i^{(j)} = g_j(\bm{x}_i).
\end{equation}
Subsequently, a dimension-specific classification head $h_j(\cdot)$ is applied to map the embedding into the corresponding class space.

To capture class-level semantics, {\Ours} maintains a set of class prototypes
$\{\bm{p}_a^{(j)}\}_{a=1}^{K_j}$ for each dimension $j$, where $\bm{p}_a^{(j)}$ corresponds to class $c_a^{(j)}$ in the $j$-th dimension.
Each prototype $\bm{p}_a^{(j)}$ estimates the centroid of the learned embeddings belonging to class $c_a^{(j)}$:
\begin{equation}\label{eq:protoinit}
\bm{p}_a^{(j)} =
\frac{1}{|\mathcal{I}_a^{(j)}|}
\sum_{i \in \mathcal{I}_a^{(j)}} \bm{z}_i^{(j)},
\end{equation}
where $\mathcal{I}_a^{(j)} = \{ i \mid y_{ij} = c_a^{(j)} \}$ denotes the index set of instances labeled as class $c_a^{(j)}$ in dimension $j$.
This definition provides a statistical characterization of class-level semantics and serves as the basis for subsequent prototype refinement.

The overall training objective of {\Ours} consists of two components: a dimension-wise classification loss and a prototypical regularization term. 
For classification, following common practice in multi-dimensional classification~\cite{aaai/Wang000H020,ijcai/HuangJZ24}, we adopt the cross-entropy loss $\mathcal{L}_{\mathrm{ce}}^{(j)}$ for each dimension to ensure predictive accuracy.
The overall classification objective is obtained by aggregating losses across all dimensions:
\begin{equation} \label{eq:crossentropy}
\mathcal{L}_{\mathrm{cls}} = \sum_{j=1}^{q} \mathcal{L}_{\mathrm{ce}}^{(j)}.
\end{equation}

For a given instance $\bm x_i$ with label $y_{ij}=c_a^{(j)}$, to impose structured semantic constraints, {\Ours} encourages embeddings $\bm{z}_i^{(j)}$ to align with their corresponding refined prototypes $\tilde{\bm{p}}_{a}^{(j)}$. 
Section~\ref{sec:refine} describes how we construct each refined prototype from cross-dimension information.
By aligning embeddings with the refined prototypes, the model effectively stabilizes the representation of underperforming classes.
This progressive alignment introduces a regularization that selectively reduces the representation variance of vulnerable classes and difficult dimensions, thereby mitigating worst-case performance degradation and naturally promoting fairness.
From an optimization perspective, directly relying on locally estimated prototypes can be unreliable when certain classes are not well learned, as inaccurate class representations may lead to suboptimal prototype estimates.
In such cases, incorporating semantic information from other dimensions becomes necessary to compensate for these unreliable local estimates, which motivates the prototype refinement mechanism introduced in Section~\ref{sec:refine}.
We employ a cosine-similarity-based regularization:
\begin{eqnarray}\label{eq:l_proto}
\mathcal{L}_{\mathrm{proto}}
&=& \sum_{j=1}^{q} \mathcal{L}_{\mathrm{proto}}^{(j)} \nonumber \\
&=& \sum_{j=1}^{q} \mathbb{E}_{(\bm{x}_i,\, y_{ij})}
\left[
1 -
\frac{
\bm{z}_i^{(j)} \cdot \tilde{\bm{p}}_{a}^{(j)}
}{
\|\bm{z}_i^{(j)}\| \, \|\tilde{\bm{p}}_{a}^{(j)}\|
}
\right].
\end{eqnarray}

We employ cosine similarity as it emphasizes directional consistency between instance embeddings and class prototypes, which better reflects semantic alignment.

Combining the classification and prototype losses for dimension $j$ gives
\begin{equation}
\mathcal{L}^{(j)} = \mathcal{L}_{\mathrm{ce}}^{(j)} + \lambda \, \mathcal{L}_{\mathrm{proto}}^{(j)},
\end{equation}
where a trade-off parameter $\lambda>0$ controls the strength of the prototypical regularization.

We consider two ways to aggregate these losses. {\Ourswo} minimizes their arithmetic mean, $\frac{1}{q}\sum_{j=1}^{q}\mathcal{L}^{(j)}$. {\Ours} emphasizes dimensions with higher losses using the LogSumExp objective (Section~S2.1 of the Supplementary Material):
\begin{eqnarray}\label{eq:LSE}
\mathcal{L}^{\mathrm{LSE}}
&=&
\frac{1}{\tau}
\log
\sum_{j=1}^{q}
\exp\!\left(\tau\,\mathcal{L}^{(j)}\right) \nonumber \\ 
&=&
\frac{1}{\tau}
\log
\sum_{j=1}^{q}
\exp\!\left(\tau\,\mathcal{L}_{\mathrm{ce}}^{(j)} + \tau\lambda\,\mathcal{L}_{\mathrm{proto}}^{(j)}\right),
\end{eqnarray}
where $\tau\ge 1$ controls the aggregation sharpness; larger $\tau$ more closely approximates $\max_j \mathcal{L}^{(j)}$. We report both variants to separate the effect of prototype refinement from that of dimension-loss aggregation. Their relative performance is dataset-dependent, and neither aggregation rule is expected to dominate uniformly.
Section~S2.2 of the Supplementary Material compares strict min-max training.




\subsection{Prototype Refinement and Update}\label{sec:refine}
Building on the basic prototype definition in Section~\ref{sec:trainobj}, we introduce a refinement mechanism to enrich class-level representations with cross-dimension semantics.
This process integrates cross-dimension semantic reference construction with class-level weighting, enabling the model to selectively synthesize informative cues from related dimensions while accounting for the reliability of local class observations.

\subsubsection{Cross-dimension Semantic Reference}

To refine the prototype of class $c_a^{(j)}$ in target dimension $j$, we construct a reference from each source dimension $j'\ne j$.
Specifically, the conditional probability $P\left(y_{ij'}=c_b^{(j')}\mid y_{ij}=c_a^{(j)}\right)$ quantifies the semantic association between class $c_a^{(j)}$ and $c_b^{(j')}$:
\begin{equation}\label{eq:conditional}
P\left(y_{ij'}=c_b^{(j')}\mid y_{ij}=c_a^{(j)}\right) =
\frac{
\left|\left\{ i \;\middle|\; y_{ij} = c_a^{(j)},\; y_{ij'} = c_b^{(j')} \right\}\right|
}{
\left|\left\{ i \;\middle|\; y_{ij} = c_a^{(j)} \right\}\right|
}.
\end{equation}

This probability determines how much semantic information from prototype $\bm p_b^{(j')}$ should be transferred to class $c_a^{(j)}$.
A larger value of $P\left(y_{ij'}=c_b^{(j')}\mid y_{ij}=c_a^{(j)}\right)$ indicates that samples of class $c_a^{(j)}$ frequently co-occur with class $c_b^{(j')}$, and therefore the corresponding prototype $\bm p_b^{(j')}$ provides more relevant guidance.
Based on this distribution, we construct a semantic reference from dimension $j'$ as a weighted combination of its class prototypes:

\begin{equation}
\bm{G}_{j,a}^{(j')} =
\sum_{b=1}^{K_{j'}} P\left(y_{ij'}=c_b^{(j')}\mid y_{ij}=c_a^{(j)}\right)\, \bm{p}_b^{(j')}.
\end{equation}
Such class-level semantic transfer allows information from well-represented or easier-to-learn classes in one dimension to flow toward under-represented or difficult classes in another dimension (please refer to Figure~\ref{fig:keyidea}), thereby alleviating class-level and dimension-level performance disparities.

Since not all dimensions provide equally selective information, we assign a support-based selectivity weight $\gamma_{j,a}^{(j')}$ to conservatively filter cross-dimensional information:
\begin{equation}\label{eq:selectivity}
\gamma_{j,a}^{(j')} =
1 -
\frac{
|\{ y_{ij'} \mid y_{ij} = c_a^{(j)} \}|
}{
K_{j'}
}.
\end{equation}
Here, the set $\{ y_{i j'} \mid y_{i j} = c_a^{(j)} \}$ represents the support of class $c_a^{(j)}$ in dimension $j'$, i.e., the distinct classes in dimension $j'$ that co-occur with $c_a^{(j)}$.
The weight measures how many candidate classes in dimension $j'$ can be excluded given $c_a^{(j)}$. A zero weight indicates that the conditioning class cannot exclude any candidate class in the source dimension; therefore, this relation is omitted from prototype aggregation. A larger value indicates stronger class-level selectivity. We retain this support-based form for its simple and conservative class-exclusion interpretation; Appendix~\ref{appd:selectivity} evaluates a conditional-entropy alternative.

Finally, we aggregate these references across all $j' \neq j$ to obtain the comprehensive semantic reference $\bm{G}_{j,a}$:
\begin{equation}\label{eq:G_ja}
\bm{G}_{j,a} =
\sum_{j' \neq j} \tilde{\gamma}_{j,a}^{(j')} \bm{G}_{j,a}^{(j')},
\end{equation}
where $\tilde{\gamma}_{j,a}^{(j')}$ is obtained by normalizing the selectivity weights across source dimensions for the target class $c_a^{(j)}$. If all source weights are zero, we set $\bm G_{j,a}=\bm 0$.
This aggregated reference provides a globally-informed semantic anchor to stabilize and refine local class representations.

\subsubsection{Class-level Weighting of Cross-dimension Information}

While the semantic reference $\bm{G}_{j,a}$ provides useful guidance, its influence should depend on how reliable the locally estimated prototype is.
With more training examples, the local prototype generally provides a more stable estimate of the class center.
In contrast, for sparsely observed classes, local estimates are often more susceptible to noise and benefit more from external semantic information.

To control the strength of cross-dimension correction, we introduce a class-dependent weighting factor:
\begin{equation}
\alpha_a^{(j)} = \frac{1}{\sqrt{N_a^{(j)}} + 1},
\end{equation}
where $N_a^{(j)}$ denotes the number of training instances belonging to class $c_a^{(j)}$ in dimension $j$. Since $\bm p_a^{(j)}$ is an empirical estimate of the class center, its sampling variability generally decreases at the standard inverse-square-root rate under a finite-variance assumption. Accordingly, $\alpha_a^{(j)}$ serves as a simple sample-size-based reliability proxy that controls the overall strength of cross-dimension correction, while $\tilde\gamma_{j,a}^{(j')}$ determines the relative contribution of source dimensions according to class-level selectivity. The additive constant avoids a singularity and bounds the weight within $(0,1]$. In the refinement below, a larger value places greater emphasis on the cross-dimension reference, whereas a smaller value keeps the refined prototype closer to its local estimate.

The refined prototype is obtained by combining the local prototype and the cross-dimension semantic reference:
\begin{equation}\label{eq:refine}
\tilde{\bm{p}}_a^{(j)} =
(1 - \alpha_a^{(j)})\, \bm{p}_a^{(j)} +
\alpha_a^{(j)}\, \bm{G}_{j,a}.
\end{equation}

\textbf{Remark.}
The refinement in Eq.~(\ref{eq:refine}) can be interpreted as a reliability-adaptive interpolation between an empirical estimate of the local class center and a dependency-weighted cross-dimension reference. The weighting follows a conservative shrinkage schedule that places greater reliance on the local prototype as its empirical estimate becomes more stable.

In practice, training is performed with mini-batches, and a single batch may not contain samples from every class.
Therefore, the class prototype $\bm p_a^{(j)}$ is maintained as a running estimate using a momentum-based update.
Let $\mathcal{B}$ denote the current mini-batch, and $\mathcal{B}_{j,a}=\{ i \in \mathcal{B} \mid y_{ij}=c_a^{(j)} \}$ be the set of samples in the batch belonging to class $c_a^{(j)}$.
When $\mathcal{B}_{j,a}$ is non-empty, we compute the batch mean embedding:
\begin{equation}
\hat{\bm p}_a^{(j)} =
\frac{1}{|\mathcal{B}_{j,a}|}
\sum_{i \in \mathcal{B}_{j,a}} \bm z_i^{(j)},
\end{equation}
use this mean to initialize the prototype on its first observation, and update it on subsequent observations by
\begin{equation}\label{eq:batchupdate}
\bm p_a^{(j)} \leftarrow \mu\,\bm p_a^{(j)} + (1-\mu)\,\hat{\bm p}_a^{(j)},
\end{equation}
where $\mu \in (0,1)$ is the momentum coefficient.
If $\mathcal{B}_{j,a}$ is empty, $\bm p_a^{(j)}$ remains unchanged.
This update allows prototypes to gradually aggregate information across batches while being robust to noisy batch statistics.
Algorithm~1 of the Supplementary Material gives the pseudocode for {\Ours}.

\section{Experiments}\label{sec:experiment}
\subsection{Experimental Setting}
\subsubsection{Datasets}\label{sec:data}
We evaluate predictive and worst-case performance on six commonly used real-world MDC datasets\footnote{https://palm.seu.edu.cn/zhangml/Resources.htm\#MDC$\_$data}. Due to space constraints, results on four datasets are presented in the main text, while the fairness results on Edm and Thyroid are reported in Appendix~\ref{appd:additional_worst}.
Table~\ref{tab:datasets} summarizes the dataset statistics, including the number of examples (\#Exam.), the number of dimensions (\#Dim.), the number of class labels in each dimension (\#Labels/Dim.), and the number of features (\#Feat.).
\begin{table}
    \begin{center}
        \caption{Dataset statistics. Here, $n$ and $x$ in last column represent numeric and nominal features, respectively.}
        \label{tab:datasets}
        \tabcolsep 0.01in
        \begin{tabular}{lcccl} 
            \hline\hline
            \textbf{data set} & \textbf{\#Exam.} & \textbf{\#Dim.} & \textbf{\#Labels/Dim.} &\textbf{\#Feat.}\\
            \hline  	
            Edm & 154 & 2 & 3 & $16n$  \\
            Enb & 768 & 2 & 2,4 & $6n$  \\
            BeLaE & 1930 & 5 & 5 & $1n,44x$ \\
            Thyroid & 9172 & 7 & 5,5,3,2,4,4,3 & $7n,22x$ \\
            CoIL2000  & 9822  & 5 & 6,10,10,4,2 & $81x$ \\ 
            Adult  & 18419 & 4 & 7,7,5,2 & $5n,5x$ \\    
            \hline\hline
        \end{tabular}
    \end{center}
\end{table}

\subsubsection{Evaluation Metrics}\label{sec:eva}

Following the problem formulation in Section~\ref{sec:setup},
we describe the evaluation metrics used in our experiments.
Standard MDC metrics are reported as references for overall predictive
performance, while our primary focus is on fairness-oriented worst-case metrics.

We adopt three commonly used metrics for overall MDC performance,
namely {\it Hamming Score} (HS), {\it Exact Match} (EM), and
{\it Sub-Exact Match} (SEM)~\cite{tkde/ReadBL14,apin/ZhuLJ16}.
Given a test set $\mathcal{S} = \{(\bm x_i, \bm y_i)\}_{i=1}^p$ and a trained
model $f$, let $r^{(i)} = \sum_{j=1}^q \mathbb{I}[\hat{y}_{ij}=y_{ij}]$ denote
the number of correctly predicted dimensions for instance $\bm x_i$,
where $\mathbb{I}[\cdot]$ is the indicator function and $\hat{y}_{ij}$ is the predicted label.
The metrics are defined as (1) ${\rm HS}_\mathcal{S}(f)=\frac{1}{p} \sum_{i=1}^p \frac{1}{q} \cdot r^{(i)}$; (2) ${\rm EM}_\mathcal{S}(f)=\frac{1}{p} \sum_{i=1}^p \mathbb{I}[r^{(i)}=q]$; (3) ${\rm SEM}_\mathcal{S}(f)=\frac{1}{p} \sum_{i=1}^p \mathbb{I}[r^{(i)} \ge q-1]$.

For fairness evaluation, we consider class-wise and dimension-wise
worst-case performance.
For class $c_a^{(j)}$ in dimension $j$, we compute the class-conditional recall
$\mathrm{Rec}_{a}^{(j)} =
\sum_i \mathbb{I}[\hat{y}_{ij}=c_a^{(j)} \wedge y_{ij}=c_a^{(j)}] /
\sum_i \mathbb{I}[y_{ij}=c_a^{(j)}]$,
and define the worst-class recall within dimension $j$ as:
\begin{equation*}
    \mathrm{WC}\text{-}\mathrm{Rec}^{(j)} = \min_{a\in\{1\dots,K_j\}} \mathrm{Rec}_{a}^{(j)}
\end{equation*}

To assess dimension-wise fairness,
we aggregate class-level recalls using balanced accuracy,
$\mathrm{BACC}^{(j)} = \frac{1}{K_j}\sum_{a=1}^{K_j}\mathrm{Rec}_{a}^{(j)}$,
and focus on the worst-performing dimension,
\begin{equation*}
\mathrm{WD}\text{-}\mathrm{BACC}
= \min_{j \in \{1,\dots,q\}} \mathrm{BACC}^{(j)}.
\end{equation*}

To further characterize extreme failure cases that may not be fully reflected by dimension-level averages, we additionally report
\begin{equation*}
\mathrm{MinWCRec}
= \min_{j \in \{1,\dots,q\}} \min_{a\in\{1\dots,K_j\}} \mathrm{Rec}_{a}^{(j)},
\end{equation*}
which captures the most vulnerable class across all dimensions.
Within each fold, $\mathrm{MinWCRec}=\min_j\mathrm{WC\text{-}Rec}^{(j)}$.
The mean of these fold-wise minima can be lower than the minimum of the dimension-wise means because the dimension with the lowest worst-class recall can vary across folds.
For each dimension $j$, we also report the variance of class recalls, $\mathrm{WCVar}^{(j)}$, and the largest such variance across dimensions, $\mathrm{MaxWCVar}=\max_j\mathrm{WCVar}^{(j)}$. Appendix~\ref{appd:imple} specifies the class sets used for evaluation.

\subsubsection{Comparing Approaches}
We evaluate the two primary instantiations of the FARM framework: {\Ourswo} with unweighted aggregation and {\Ours} with LogSumExp aggregation. We evaluate {\Ours} and {\Ourswo} against five baselines, comprising three state-of-the-art MDC methods and two recent fairness-oriented approaches.
All models are configured following the hyperparameters recommended in their original publications. 
For {\fairdro} and {\fmss}, we treat the classes within each output dimension as groups and compute the corresponding fairness loss for that dimension. We aggregate the dimension-specific losses and optimize them jointly (Appendix~\ref{appd:imple}).
We also compare {\Ours} with a large language model (LLM) trained by supervised fine-tuning (SFT) on text representations of the tabular inputs (Section~S5 of the Supplementary Material).
\begin{itemize}
    \item {\lead}~\cite{pr/ZhangZYLLLW26}: Jointly learns label-specific feature representations and constructs the classifier through sparse learning while incorporating label correlations. 
    
    \item {\dcom}~\cite{icml/00030Z25}: Identifies a latent factor that introduces partial conditional independence among class variables. 
    
    \item {\pist}~\cite{ijcai/HuangJZ24}: Learns dimension-specific features in dimension pairs to consider both the specific characteristics of each dimension and class dependencies.

    \item {\fmss}~\cite{SinigagliaSartorCecconSusto2025}: Learns specialized representations by modulating shared features with group-specific characteristic functions, enabling the classifier to capture group-dependent predictive patterns while preserving a unified decision structure.
    
    \item {\fairdro}~\cite{iclr/JungPCM23}: Formulates group fairness as a class-wise robust optimization problem and dynamically reweights class-specific losses to minimize the worst-group risk.
    
\end{itemize}

\subsubsection{Implementation Details} \label{sec:implementation}
The trade-off parameter $\lambda$ for prototype regularization and the LogSumExp temperature $\tau$ are fixed to $0.1$ and $5.0$, respectively, across all datasets. For each dimension, $g_j$ is a one-hidden-layer MLP with 512 hidden and output units, followed by a linear classification head whose output size is $K_j$. The encoders use ReLU activations. We train FARM\footnote{FARM implementation: \url{https://github.com/tengingit/FARM-KDD-2027}.} and FARM-v for 500 epochs using SGD with batch size 512, momentum 0.9, and weight decay $10^{-4}$; results from the final epoch are reported. The learning rate is held at $0.1$ for the first 100 epochs and then cosine-annealed to zero. Local prototypes are updated from the first mini-batch with $\mu=0.9$, and prototype regularization is activated after a 100-epoch warm-up. Appendix~\ref{appd:imple} gives implementation details.

\begin{table}[htbp]
\centering
\caption{Two-fold worst-case results on Enb (mean$\pm$std.).}
\label{tab:enb_wcacc}
\resizebox{\linewidth}{!}{
\begin{tabular}{l|cccc}
\hline
\hline
\textbf{Method} & WC-Rec$^{(1)}$~$\uparrow$ & WC-Rec$^{(2)}$~$\uparrow$ & WD-BAcc~$\uparrow$ & MinWCRec~$\uparrow$ \\
\hline
{\fairdro} & \underline{.492$\pm$.080$^{\bullet}$} & .049$\pm$.098$^{\bullet}$ & .245$\pm$.055$^{\bullet}$ & .049$\pm$.098$^{\bullet}$ \\
{\fmss} & .430$\pm$.081$^{\bullet}$ & \cellcolor{gray!25}\cellcolor{gray!25}0.00$\pm$0.00$^{\bullet}$ & .234$\pm$.028$^{\bullet}$ & \cellcolor{gray!25}\cellcolor{gray!25}0.00$\pm$0.00$^{\bullet}$ \\
{\dcom} & \textbf{1.00$\pm$0.00} & .848$\pm$.084$^{\bullet}$ & \underline{.954$\pm$.022$^{\bullet}$} & .848$\pm$.084$^{\bullet}$ \\
{\pist} & \textbf{1.00$\pm$0.00} & \cellcolor{gray!25}\cellcolor{gray!25}0.00$\pm$0.00$^{\bullet}$ & .443$\pm$.058$^{\bullet}$ & \cellcolor{gray!25}\cellcolor{gray!25}0.00$\pm$0.00$^{\bullet}$ \\
{\lead} & \textbf{1.00$\pm$0.00} & .076$\pm$.046$^{\bullet}$ & .703$\pm$.027$^{\bullet}$ & .076$\pm$.046$^{\bullet}$ \\
\hline
{\Ourswo} & \textbf{1.00$\pm$0.00} & \underline{.886$\pm$.048$^{\bullet}$} & .941$\pm$.031$^{\bullet}$ & \underline{.886$\pm$.048$^{\bullet}$} \\
{\Ours} & \textbf{1.00$\pm$0.00} & \textbf{.969$\pm$.030} & \textbf{.988$\pm$.014} & \textbf{.969$\pm$.030} \\
\hline
\hline
\end{tabular}
}
\end{table}

\begin{table*}[htbp]
\centering
\caption{Two-fold worst-case results on BeLaE (mean$\pm$std.).}
\label{tab:belae_wcacc}
\begin{tabular}{l|ccccccc}
\hline
\hline
\textbf{Method} & WC-Rec$^{(1)}$~$\uparrow$ & WC-Rec$^{(2)}$~$\uparrow$ & WC-Rec$^{(3)}$~$\uparrow$ & WC-Rec$^{(4)}$~$\uparrow$ & WC-Rec$^{(5)}$~$\uparrow$ & WD-BAcc~$\uparrow$ & MinWCRec~$\uparrow$ \\
\hline
{\fairdro} & \cellcolor{gray!25}0.00$\pm$0.00$^{\bullet}$ & .039$\pm$.028$^{\bullet}$ & \cellcolor{gray!25}0.00$\pm$0.00$^{\bullet}$ & .010$\pm$.020$^{\bullet}$ & \cellcolor{gray!25}0.00$\pm$0.00$^{\bullet}$ & .179$\pm$.011$^{\bullet}$ & \cellcolor{gray!25}0.00$\pm$0.00$^{\bullet}$ \\
{\fmss} & \cellcolor{gray!25}0.00$\pm$0.00$^{\bullet}$ & .044$\pm$.050$^{\bullet}$ & \cellcolor{gray!25}0.00$\pm$0.00$^{\bullet}$ & .040$\pm$.027$^{\bullet}$ & .009$\pm$.027$^{\bullet}$ & .165$\pm$.009$^{\bullet}$ & \cellcolor{gray!25}0.00$\pm$0.00$^{\bullet}$ \\
{\dcom} & .055$\pm$.055$^{\bullet}$ & .121$\pm$.075$^{\bullet}$ & .042$\pm$.044$^{\bullet}$ & .225$\pm$.061$^{\bullet}$ & .010$\pm$.016$^{\bullet}$ & .275$\pm$.014$^{\bullet}$ & .003$\pm$.010$^{\bullet}$ \\
{\pist} & \cellcolor{gray!25}0.00$\pm$0.00$^{\bullet}$ & .067$\pm$.065$^{\bullet}$ & \cellcolor{gray!25}0.00$\pm$0.00$^{\bullet}$ & .013$\pm$.038$^{\bullet}$ & \cellcolor{gray!25}0.00$\pm$0.00$^{\bullet}$ & .262$\pm$.021$^{\bullet}$ & \cellcolor{gray!25}0.00$\pm$0.00$^{\bullet}$ \\
{\lead} & .020$\pm$.042$^{\bullet}$ & .008$\pm$.017$^{\bullet}$ & \cellcolor{gray!25}0.00$\pm$0.00$^{\bullet}$ & .011$\pm$.022$^{\bullet}$ & \cellcolor{gray!25}0.00$\pm$0.00$^{\bullet}$ & .236$\pm$.015$^{\bullet}$ & \cellcolor{gray!25}0.00$\pm$0.00$^{\bullet}$ \\
\hline
{\Ourswo} & \textbf{.174$\pm$.078} & \textbf{.242$\pm$.077} & \textbf{.210$\pm$.097$^{\circ}$} & \textbf{.373$\pm$.050$^{\circ}$} & \textbf{.168$\pm$.066} & \textbf{.319$\pm$.034} & \textbf{.106$\pm$.072} \\
{\Ours} & \underline{.147$\pm$.087} & \underline{.212$\pm$.062} & \underline{.170$\pm$.093} & \underline{.331$\pm$.069} & \underline{.154$\pm$.064} & \underline{.310$\pm$.036} & \underline{.078$\pm$.070} \\
\hline
\hline
\end{tabular}
\end{table*}

\begin{table*}[htbp]
\centering
\caption{Two-fold worst-case results on CoIL2000 (mean$\pm$std.).}
\label{tab:coil2000_wcacc}
\begin{tabular}{l|ccccccc}
\hline
\hline
\textbf{Method} & WC-Rec$^{(1)}$~$\uparrow$ & WC-Rec$^{(2)}$~$\uparrow$ & WC-Rec$^{(3)}$~$\uparrow$ & WC-Rec$^{(4)}$~$\uparrow$ & WC-Rec$^{(5)}$~$\uparrow$ & WD-BAcc~$\uparrow$ & MinWCRec~$\uparrow$ \\
\hline
{\fairdro} & \cellcolor{gray!25}0.00$\pm$0.00$^{\bullet}$ & .002$\pm$.006$^{\bullet}$ & \cellcolor{gray!25}0.00$\pm$0.00$^{\bullet}$ & .027$\pm$.029$^{\bullet}$ & .059$\pm$.032$^{\bullet}$ & .097$\pm$.008$^{\bullet}$ & \cellcolor{gray!25}0.00$\pm$0.00$^{\bullet}$ \\
{\fmss} & \cellcolor{gray!25}0.00$\pm$0.00$^{\bullet}$ & \cellcolor{gray!25}0.00$\pm$0.00$^{\bullet}$ & \cellcolor{gray!25}0.00$\pm$0.00$^{\bullet}$ & .026$\pm$.023$^{\bullet}$ & .053$\pm$.012$^{\bullet}$ & .098$\pm$.007$^{\bullet}$ & \cellcolor{gray!25}0.00$\pm$0.00$^{\bullet}$ \\
{\dcom} & .767$\pm$.127 & \textbf{.902$\pm$.105} & \textbf{.257$\pm$.327} & .067$\pm$.024$^{\bullet}$ & .053$\pm$.035$^{\bullet}$ & .505$\pm$.008 & \underline{.024$\pm$.032} \\
{\pist} & .025$\pm$.075$^{\bullet}$ & .079$\pm$.126$^{\bullet}$ & .070$\pm$.210 & .012$\pm$.016$^{\bullet}$ & .040$\pm$.037$^{\bullet}$ & .447$\pm$.045$^{\bullet}$ & \cellcolor{gray!25}0.00$\pm$0.00$^{\bullet}$ \\
{\lead} & .621$\pm$.229$^{\bullet}$ & .516$\pm$.189$^{\bullet}$ & \underline{.152$\pm$.253} & .025$\pm$.030$^{\bullet}$ & .040$\pm$.036$^{\bullet}$ & .399$\pm$.010$^{\bullet}$ & .008$\pm$.017 \\
\hline
{\Ourswo} & \underline{.778$\pm$.136} & \underline{.895$\pm$.073} & \textbf{.257$\pm$.327} & \underline{.090$\pm$.050} & \underline{.112$\pm$.056} & \textbf{.510$\pm$.021} & .024$\pm$.032 \\
{\Ours} & \textbf{.785$\pm$.129} & \underline{.895$\pm$.073} & \textbf{.257$\pm$.327} & \textbf{.102$\pm$.051} & \textbf{.115$\pm$.057} & \underline{.508$\pm$.007} & \textbf{.029$\pm$.036} \\
\hline
\hline
\end{tabular}
\end{table*}

\begin{table*}[htbp]
\centering
\caption{Two-fold worst-case results on Adult (mean$\pm$std.).}
\label{tab:adult_wcacc}
\begin{tabular}{l|cccccc}
\hline
\hline
\textbf{Method} & WC-Rec$^{(1)}$~$\uparrow$ & WC-Rec$^{(2)}$~$\uparrow$ & WC-Rec$^{(3)}$~$\uparrow$ & WC-Rec$^{(4)}$~$\uparrow$ & WD-BAcc~$\uparrow$ & MinWCRec~$\uparrow$ \\
\hline
{\fairdro} & .093$\pm$.008$^{\bullet}$ & .070$\pm$.023$^{\bullet}$ & .049$\pm$.021$^{\bullet}$ & .447$\pm$.030$^{\bullet}$ & .143$\pm$.007$^{\bullet}$ & .046$\pm$.019$^{\bullet}$ \\
{\fmss} & .023$\pm$.007$^{\bullet}$ & .026$\pm$.012$^{\bullet}$ & .050$\pm$.012$^{\bullet}$ & .389$\pm$.017$^{\bullet}$ & .141$\pm$.006$^{\bullet}$ & .020$\pm$.007$^{\bullet}$ \\
{\dcom} & .124$\pm$.021$^{\bullet}$ & .114$\pm$.021$^{\bullet}$ & \textbf{.459$\pm$.028} & \underline{.831$\pm$.017} & \textbf{.362$\pm$.020$^{\circ}$} & .106$\pm$.016$^{\bullet}$ \\
{\pist} & .068$\pm$.014$^{\bullet}$ & .101$\pm$.025$^{\bullet}$ & .446$\pm$.027 & .830$\pm$.013 & .335$\pm$.019$^{\bullet}$ & .065$\pm$.015$^{\bullet}$ \\
{\lead} & .138$\pm$.022$^{\bullet}$ & .118$\pm$.026 & .387$\pm$.037$^{\bullet}$ & .822$\pm$.012$^{\bullet}$ & .342$\pm$.019 & .113$\pm$.024 \\
\hline
{\Ourswo} & \underline{.151$\pm$.024$^{\bullet}$} & \textbf{.150$\pm$.033$^{\circ}$} & .443$\pm$.028 & .815$\pm$.023$^{\bullet}$ & \underline{.355$\pm$.022$^{\circ}$} & \textbf{.136$\pm$.026} \\
{\Ours} & \textbf{.185$\pm$.026} & \underline{.131$\pm$.028} & \underline{.451$\pm$.024} & \textbf{.835$\pm$.014} & .343$\pm$.016 & \underline{.130$\pm$.027} \\
\hline
\hline
\end{tabular}
\end{table*}

\subsection{Experimental Results}
Main experimental results are reported in
Table~\ref{tab:enb_wcacc}--Table~\ref{tab:adult_wcacc}.
Due to space constraints, additional fairness results on Edm and Thyroid are reported in Appendix~\ref{appd:additional_worst}. Tables~S2--S7 and~S8--S10 of the Supplementary Material report variance-related metrics and overall classification performance, respectively.
Tables~\ref{tab:enb_wcacc}--\ref{tab:adult_wcacc} report ten-fold means and standard deviations. Bold and underlined entries denote the best and second-best results, respectively; gray cells indicate zero values in all folds. The symbols $\bullet$ and $\circ$ mark cases where {\Ours} is significantly superior or inferior to the compared method under a pairwise $t$-test~\cite{jmlr/Demsar06,fcs/JiaLZ25} at the 0.05 level.
Figure~S6 of the Supplementary Material provides t-SNE visualizations~\cite{Maaten2008VisualizingDU} of the original features and learned embeddings for the first two dimensions of the first CoIL2000 fold.

From the reported experimental results, we make the following observations:

\begin{itemize}
\item Across the evaluated datasets, {\Ours} and {\Ourswo} attain the best or second-best results on most reported worst-case metrics. Compared with conventional MDC methods, which often achieve competitive average accuracy by concentrating optimization on easier dimensions, the proposed variants alleviate severe performance degradation on the most challenging dimensions. Notably, several baselines exhibit zero worst-class recall on certain dimensions, indicating a total failure on specific classes.
\item Comparing the two proposed variants reveals complementary strengths. The unweighted variant {\Ourswo} is particularly strong when several dimensions require balanced treatment, whereas {\Ours} can better emphasize the most difficult dimensions through its LogSumExp aggregation. This behavior reflects the distinct emphasis of the two objectives on balanced dimension-level performance and extreme worst-case reliability.
\item Several baselines remain competitive on overall MDC metrics while performing worse on worst-case criteria. This shows that aggregate performance can conceal localized class- or dimension-level failures.
\end{itemize}

\begin{figure*}
    \centering
    \includegraphics[width=1.0\linewidth]{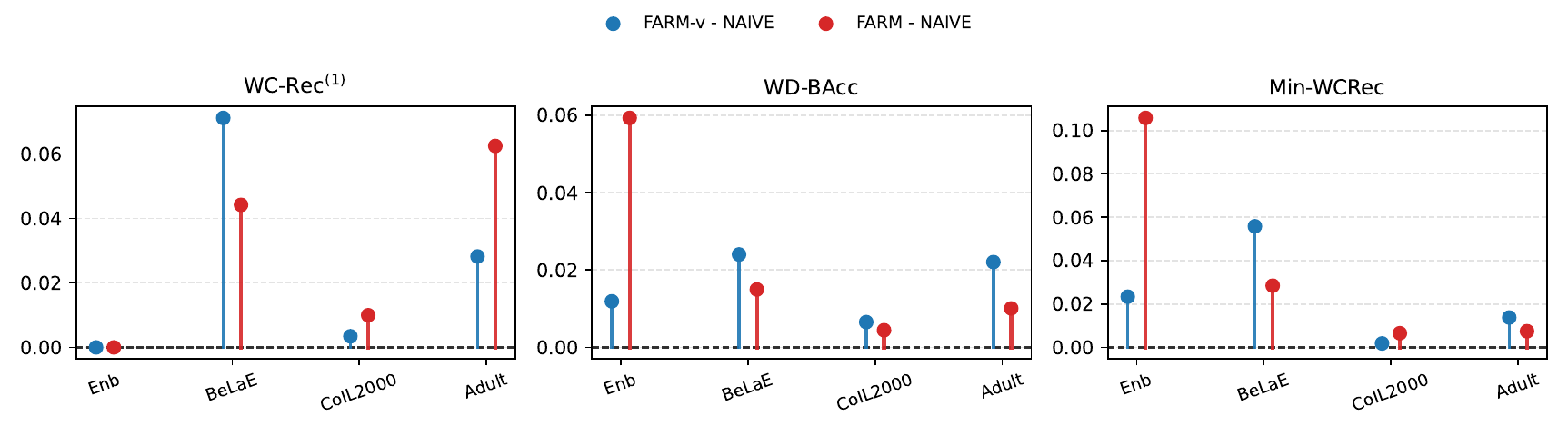}
    \caption{The performance difference between the proposed methods and \textsc{Naive}, where positive values indicate improvements.}
    \Description{ablation study}
    \label{fig:ablation_delta}
\end{figure*}

\begin{figure*}
    \centering
    \includegraphics[width=0.95\linewidth]{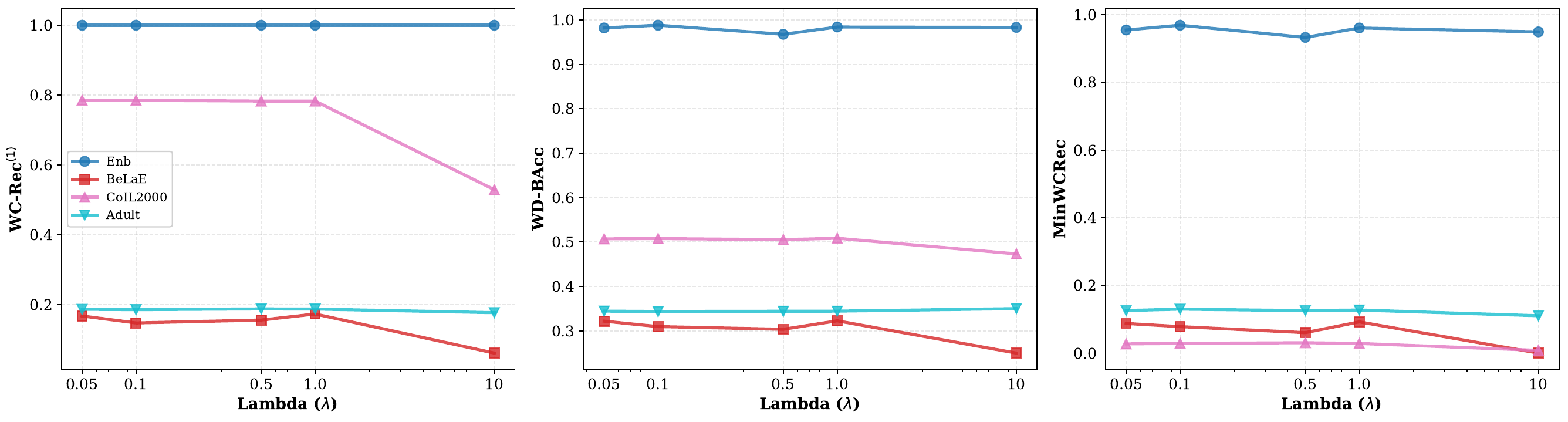}
    \caption{Parameter sensitivity with respect to the prototype loss weight $\lambda$. We fix $\tau = 5.0$ and vary $\lambda \in \{0.05, 0.1, 0.5, 1.0, 10\}$.}
    \Description{sensitivity on lambda}
    \label{fig:sen_lam}
\end{figure*}

\subsection{Further Analysis}
Given that the number of dimensions varies across different datasets (see Table~\ref{tab:datasets}), we conduct further analysis using WC-Rec$^{(1)}$ as a representative class-level metric,
along with the global metrics WD-BAcc and MinWCRec. 
Results for the remaining dimensions are provided in Section~S4.2 of the Supplementary Material.

\subsubsection{Ablation Studies}\label{sec:ablation}
To validate the effectiveness of the designed prototype regularization, we compare {\Ours} with a naive version named \textsc{Naive}, which conducts dimension-specific representation learning only and discards the loss term $\mathcal{L}_{\mathrm{proto}}$ (i.e., $\lambda=0$ without LogSumExp aggregation). As shown in Fig.~\ref{fig:ablation_delta}, both {\Ours} and {\Ourswo} generally improve fairness-related metrics over the \textsc{Naive} baseline.

Table~\ref{tab:cdr_aggregation} in Appendix~\ref{app:cdr_ablation} tests two choices: whether to refine each local class prototype using information from other dimensions (cross-dimension refinement, or CDR; Eq.~\eqref{eq:refine}), and how to aggregate the dimension losses. We vary each choice while holding the other fixed.
Adding CDR improves both metrics under either aggregation rule on Edm, BeLaE, Adult, and CoIL2000. On Enb, switching from mean aggregation to LogSumExp improves both metrics with CDR and lowers both without CDR, showing that the effect of aggregation depends on whether refinement is enabled. On Thyroid, CDR lowers WD-BAcc and improves MinWCRec under mean aggregation, while both reported means are unchanged under LogSumExp.
With cross-dimension refinement enabled, we compare the normalized relevance weights $\tilde{\gamma}_{j,a}^{(j')}$ in Eq.~\eqref{eq:G_ja} with equal weights across source dimensions. In Table~\ref{tab:uniform_weights}, {\Ours} has higher means on both metrics on Enb, CoIL2000, and Thyroid. The two weighting schemes each lead on one metric on Edm, BeLaE, and Adult.

\begin{table}[t]
    \centering
    \caption{Ablation of source-dimension weights in cross-dimension refinement. Entries are ten-fold means of WD-BAcc / MinWCRec. Uniform assigns equal weight to each source dimension.}
    \label{tab:uniform_weights}
    \small
    \begin{tabular}{lcc}
        \toprule
        Dataset & {\Ours} & Uniform \\
        \midrule
        Edm & \textbf{.635} / .474 & .631 / \textbf{.488} \\
        BeLaE & \textbf{.310} / .078 & .308 / \textbf{.079} \\
        Enb & \textbf{.988} / \textbf{.969} & .979 / .948 \\
        Adult & .343 / \textbf{.130} & \textbf{.345} / .122 \\
        CoIL2000 & \textbf{.508} / \textbf{.029} & .500 / .008 \\
        Thyroid & \textbf{.304} / \textbf{.016} & .303 / .000 \\
        \bottomrule
    \end{tabular}
\end{table}

\subsubsection{Distribution of Prototype Refinement Weights}
In Eq.~\eqref{eq:refine}, $\alpha$ controls the strength of cross-dimension refinement: classes with fewer training samples receive larger weights on the cross-dimension reference. Table~\ref{tab:alpha_distribution} summarizes this variation across classes, dimensions, and folds. For example, the middle half of the weights spans 0.011 to 0.198 on Thyroid and 0.015 to 0.029 on Adult. This shows how much the refinement weight can vary within a dataset as class support changes.

\begin{table}[htbp]
    \centering
    \caption{Prototype refinement weights $\alpha$ across classes, dimensions, and folds (Q1 and Q3 denote quartiles).}
    \label{tab:alpha_distribution}
    \small
    \begin{tabular}{lrrrr}
        \toprule
        Dataset & Q1 & Median & Q3 & Mean \\
        \midrule
        Adult & 0.015 & 0.023 & 0.029 & 0.038 \\
        BeLaE & 0.041 & 0.054 & 0.072 & 0.058 \\
        CoIL2000 & 0.024 & 0.039 & 0.097 & 0.079 \\
        Edm & 0.102 & 0.153 & 0.187 & 0.167 \\
        Enb & 0.051 & 0.063 & 0.064 & 0.071 \\
        Thyroid & 0.011 & 0.072 & 0.198 & 0.118 \\
        \bottomrule
    \end{tabular}
\end{table}

\subsubsection{Parameter Sensitivity}\label{sec:sen}
Figure~\ref{fig:sen_lam} shows how the prototype loss weight $\lambda$ affects worst-case performance. Large values can favor prototype alignment at the expense of class discrimination. Increasing the LogSumExp temperature $\tau$ gives greater weight to high-loss dimensions, but the metrics fluctuate only slightly from $\tau=1$ to $5$ and change little thereafter (Figure~S4 of the Supplementary Material). Warm-up duration has a more dataset-dependent effect (Table~S11 of the Supplementary Material).

\section{Conclusion}\label{sec:conclusion}
In this paper, we identify and address a critical blind spot in traditional multi-dimensional classification: the significant performance disparities across heterogeneous dimensions and classes. We establish Fair Multi-Dimensional Classification as a new learning paradigm, shifting the optimization focus from global averages to two-fold fairness at both the class and dimension levels. To tackle the unique challenges of this paradigm, we propose FARM, a novel approach that leverages structural semantic knowledge and cross-dimension dependencies to refine prototypes for underperforming classes. Across six real-world datasets, FARM generally improves worst-case reliability while maintaining competitive overall predictive performance against state-of-the-art MDC and fairness-oriented baselines. These findings highlight the value of jointly assessing class- and dimension-level reliability in MDC. 
Future work may extend this framework through adaptive dimension aggregation and richer forms of cross-dimension semantic modeling across heterogeneous output spaces.



\clearpage
\bibliographystyle{ACM-Reference-Format}
\bibliography{sample-base}

\appendix
\section{More Details about Implementation}\label{appd:imple}
On Adult, CoIL2000, Edm, and Thyroid, the same class exclusions apply to every method when computing $\mathrm{WC\text{-}Rec}^{(j)}$, MinWCRec, $\mathrm{WCVar}^{(j)}$, and MaxWCVar. All classes are retained in training and in the evaluation of WD-BAcc, HS, EM, and SEM.
Detailed excluded classes are as follows:
\begin{itemize}
    \item CoIL2000: class {\it 50-62\%} in dimension {\tt Roman catholic}, and class {\it f100-199} in dimension {\tt contribution private third party insurance}.
    \item Adult: \texttt{workclass} (\textit{without-pay}), \texttt{marital-status} (\textit{married-\allowbreak spouse-\allowbreak absent}, \textit{Married-\allowbreak AF-\allowbreak spouse}), and \texttt{race} (\textit{Amer-\allowbreak Indian-\allowbreak Eskimo}, \textit{other}).
    \item Edm: class {\it increase} in dimension {\tt flow control}.
    \item Thyroid: classes {\it T3 toxic} and {\it toxic goitre} in \textsf{hyperthyroid condition}; {\it compensated hypothyroid} in \textsf{hypothyroid condition}; {\it decreased binding protein} in \textsf{binding protein condition}; {\it consistent with replacement therapy} and {\it underreplaced} in \textsf{replacement therapy condition}; and {\it antithyroid drugs}, {\it I131 treatment}, and {\it surgery} in \textsf{antithyroid treatment condition}.
\end{itemize}
BeLaE and Enb use all classes for every metric.
The excluded classes on Adult and CoIL2000 are part of the strict worst case. When all classes are included, every compared method obtains zero recall on the excluded classes on those two datasets in every fold, so the all-class MinWCRec is zero for every method on both datasets. The reported worst-class metrics compare methods over the same remaining classes. Learning to predict the excluded classes remains an open problem for all the evaluated methods, including {\Ours}.

In our paradigm, dimension-wise performance cannot be evaluated by partitioning the dataset into disjoint groups based on a specific attribute, since each dimension is defined over the same set of instances.
Consequently, when implementing fairness-oriented baselines in the MDC setting, we apply these methods independently within each dimension, where fairness-related objectives are computed over the class space of that dimension.
The resulting dimension-specific losses are then aggregated and jointly optimized to train the overall model.


\section{More Experimental Results}\label{appd:moreexp}
\subsection{Additional Worst-Case Results}\label{appd:additional_worst}

To complete the fairness evaluation, we report the worst-class and worst-dimension results on Edm and Thyroid in Table~\ref{tab:edm_wcacc} and Table~\ref{tab:thyroid_wcacc}, respectively. These results are deferred to the appendix due to space constraints. {\Ours} remains competitive across both datasets and improves several worst-case metrics, although it does not uniformly dominate every baseline.
\begin{table}[!h]
\centering
\caption{Experimental results (mean$\pm$std.) in terms of worst-performing metrics on Edm. The best (second best) results are highlighted in boldface (underline). Gray cells mark zero values in all folds. In addition, $\bullet$/$\circ$ indicates whether FARM is significantly superior/inferior to other compared approaches with pairwise t-test at 0.05 significance level.}
\label{tab:edm_wcacc}
\resizebox{236.31bp}{!}{%
\begin{tabular}{l|cccc}
\hline
\hline
\textbf{Method} & WC-Rec$^{(1)}$~$\uparrow$ & WC-Rec$^{(2)}$~$\uparrow$ & WD-BAcc~$\uparrow$ & MinWCRec~$\uparrow$ \\
\hline
{\fairdro} & .067$\pm$.200$^{\bullet}$ & .088$\pm$.136$^{\bullet}$ & .311$\pm$.117$^{\bullet}$ & .025$\pm$.075$^{\bullet}$ \\
{\fmss} & .212$\pm$.378$^{\bullet}$ & .225$\pm$.224$^{\bullet}$ & .253$\pm$.095$^{\bullet}$ & .103$\pm$.201$^{\bullet}$ \\
{\dcom} & .552$\pm$.340 & \underline{.585$\pm$.159} & .630$\pm$.159 & .443$\pm$.255 \\
{\pist} & .100$\pm$.300$^{\bullet}$ & .384$\pm$.285 & .396$\pm$.117$^{\bullet}$ & \cellcolor{gray!25}0.00$\pm$0.00$^{\bullet}$ \\
{\lead} & \underline{.617$\pm$.304} & \textbf{.655$\pm$.191} & \textbf{.694$\pm$.186} & \textbf{.530$\pm$.253} \\
\hline
{\Ourswo} & .597$\pm$.264 & .533$\pm$.196 & .622$\pm$.175 & .437$\pm$.222 \\
{\Ours} & \textbf{.630$\pm$.291} & .583$\pm$.175 & \underline{.635$\pm$.161} & \underline{.474$\pm$.212} \\
\hline
\hline
\end{tabular}%
}
\end{table}

\begin{table*}[htbp]
\centering
\caption{Experimental results (mean$\pm$std.) in terms of worst-performing metrics on Thyroid. The best (second best) results are highlighted in boldface (underline). Gray cells mark zero values in all folds. In addition, $\bullet$/$\circ$ indicates whether FARM is significantly superior/inferior to other compared approaches with pairwise t-test at 0.05 significance level.}
\label{tab:thyroid_wcacc}
\resizebox{\textwidth}{!}{
\begin{tabular}{l|ccccccccc}
\hline
\hline
\textbf{Method} & WC-Rec$^{(1)}$~$\uparrow$ & WC-Rec$^{(2)}$~$\uparrow$ & WC-Rec$^{(3)}$~$\uparrow$ & WC-Rec$^{(4)}$~$\uparrow$ & WC-Rec$^{(5)}$~$\uparrow$ & WC-Rec$^{(6)}$~$\uparrow$ & WC-Rec$^{(7)}$~$\uparrow$ & WD-BAcc~$\uparrow$ & MinWCRec~$\uparrow$ \\
\hline
{\fairdro} & .008$\pm$.017$^{\bullet}$ & .021$\pm$.028$^{\bullet}$ & .108$\pm$.033$^{\bullet}$ & .210$\pm$.044$^{\bullet}$ & .010$\pm$.030$^{\bullet}$ & 1.00$\pm$0.00$^{\bullet}$ & .013$\pm$.038 & .210$\pm$.022$^{\bullet}$ & \cellcolor{gray!25}0.00$\pm$0.00 \\
{\fmss} & .004$\pm$.012$^{\bullet}$ & .016$\pm$.022$^{\bullet}$ & .014$\pm$.018$^{\bullet}$ & .059$\pm$.025$^{\bullet}$ & .006$\pm$.019$^{\bullet}$ & 1.00$\pm$0.00 & \cellcolor{gray!25}0.00$\pm$0.00$^{\bullet}$ & .216$\pm$.020$^{\bullet}$ & \cellcolor{gray!25}0.00$\pm$0.00 \\
{\dcom} & .302$\pm$.303 & .015$\pm$.013$^{\bullet}$ & \textbf{.522$\pm$.063} & \underline{.513$\pm$.065$^{\bullet}$} & \textbf{.877$\pm$.101$^{\circ}$} & 1.00$\pm$0.00 & \textbf{.065$\pm$.076} & .310$\pm$.052 & .005$\pm$.010 \\
{\pist} & \cellcolor{gray!25}0.00$\pm$0.00$^{\bullet}$ & \cellcolor{gray!25}0.00$\pm$0.00$^{\bullet}$ & \cellcolor{gray!25}0.00$\pm$0.00$^{\bullet}$ & \cellcolor{gray!25}0.00$\pm$0.00$^{\bullet}$ & \cellcolor{gray!25}0.00$\pm$0.00$^{\bullet}$ & {1.00$\pm$0.00} & \cellcolor{gray!25}0.00$\pm$0.00$^{\bullet}$ & .225$\pm$.025$^{\bullet}$ & \cellcolor{gray!25}0.00$\pm$0.00 \\
{\lead} & .208$\pm$.175 & .021$\pm$.026$^{\bullet}$ & .406$\pm$.047$^{\bullet}$ & .319$\pm$.065$^{\bullet}$ & .422$\pm$.126$^{\bullet}$ & 1.00$\pm$0.00 & .040$\pm$.054 & \textbf{.319$\pm$.045} & \cellcolor{gray!25}0.00$\pm$0.00 \\
\hline
{\Ourswo} & \textbf{.330$\pm$.332} & \underline{.123$\pm$.062$^{\bullet}$} & \underline{.496$\pm$.058} & \textbf{.588$\pm$.056} & .641$\pm$.139 & 1.00$\pm$0.00 & .047$\pm$.053 & \underline{.311$\pm$.046} & \underline{.011$\pm$.023} \\
{\Ours} & \underline{.317$\pm$.318} & \textbf{.230$\pm$.091} & \underline{.496$\pm$.058} & \textbf{.588$\pm$.056} & \underline{.664$\pm$.128} & 1.00$\pm$0.00 & \underline{.051$\pm$.055} & .304$\pm$.041 & \textbf{.016$\pm$.032} \\
\hline
\hline
\end{tabular}
}
\end{table*}

\subsection{Worst-Dimension Consistency}\label{appd:WDconsistency}
\begin{figure}[H]
    \centering
    \includegraphics[width=\columnwidth]{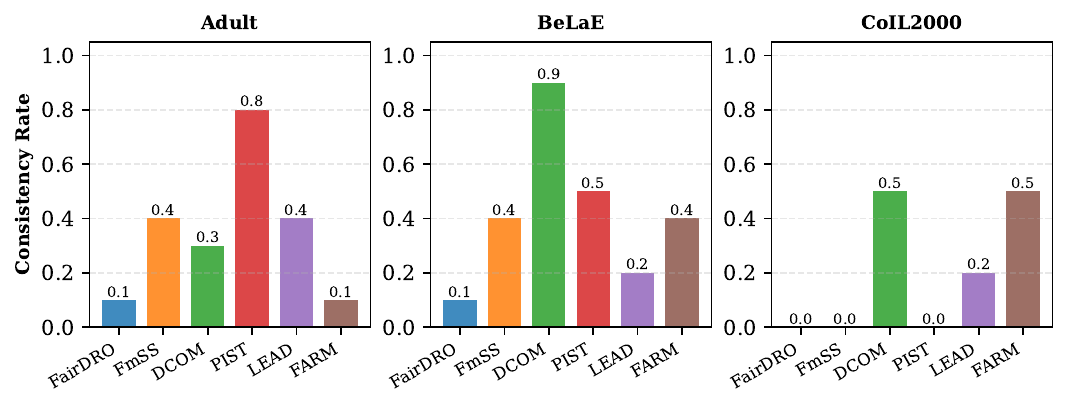}
    \caption{Consistency between the worst-performing dimension and the dimension containing the globally worst-performing class over 10-fold cross-validation. For each fold, consistency holds when the dimension with the lowest BACC is also the dimension with the lowest WC-Rec. The bar reports the fraction of consistent folds, with higher values indicating stronger alignment.}
    \Description{Worst dimension consistency}
    \label{fig:worstconsistency}
\end{figure}

This analysis is conducted using the proposed approaches and several standard baseline approaches, all of which are described in the main text.
We examine whether the worst-off dimension aligns with the dimension containing the globally worst-off class.
For each fold, we compare the dimension with the lowest balanced accuracy against the dimension with the lowest WC-Rec, and report the fraction of folds in which they coincide; the formal metric definitions are provided in Section~\ref{sec:eva}.
As shown in Figure~\ref{fig:worstconsistency}, the consistency rate varies substantially across datasets and approaches and is often well below one. Thus, the worst-performing dimension does not necessarily contain the globally worst-performing class.
This phenomenon highlights the structural complexity of MDC: failures may manifest at different levels, and dimension-level degradation does not always align with class-level extremes. 
This motivates the proposed paradigm to address dimension-level and class-level performance gaps together in a systematic way.

\section{Additional Refinement Analyses}\label{app:refinement}
\subsection{Cross-Dimension Refinement}\label{app:cdr_ablation}
Table~\ref{tab:cdr_aggregation} compares CDR on and off under mean and LogSumExp aggregation across all six datasets.
\begin{table}[t]
    \centering
    \caption{Ablation of cross-dimension refinement (CDR) and dimension-loss aggregation. All variants retain local prototype regularization. Entries are ten-fold means of WD-BAcc / MinWCRec. LSE denotes LogSumExp.}
    \label{tab:cdr_aggregation}
    \small
    \setlength{\tabcolsep}{3pt}
    \begin{tabular}{@{}lcccc@{}}
        \toprule
        & \multicolumn{2}{c}{Without CDR} & \multicolumn{2}{c}{With CDR} \\
        \cmidrule(lr){2-3}\cmidrule(l){4-5}
        Dataset & Mean & LSE & Mean & LSE \\
        \midrule
        Edm      & .574 / .376 & .629 / .447 & .622 / .437 & \textbf{.635} / \textbf{.474} \\
        Enb      & .963 / .910 & .848 / .689 & .941 / .886 & \textbf{.988} / \textbf{.969} \\
        Adult    & .339 / .124 & .328 / .119 & \textbf{.355} / \textbf{.136} & .343 / .130 \\
        CoIL2000 & .505 / .016 & .503 / .021 & \textbf{.510} / .024 & .508 / \textbf{.029} \\
        BeLaE    & .283 / .028 & .287 / .066 & \textbf{.319} / \textbf{.106} & .310 / .078 \\
        Thyroid  & \textbf{.317} / .000 & .304 / \textbf{.016} & .311 / .011 & .304 / \textbf{.016} \\
        \bottomrule
    \end{tabular}
\end{table}

\subsection{Alternative Definition of the Selectivity Weight}\label{appd:selectivity}
The support-based weight in Eq.~\eqref{eq:selectivity} depends only on which source classes co-occur with the target class. To examine whether the frequency distribution within this support changes the results, we replace it with a normalized conditional-entropy weight. Using the conditional probabilities defined in Eq.~\eqref{eq:conditional}, the entropy is
\begin{equation}
\begin{aligned}
H_{j,a}^{(j')}&=-\sum_{b=1}^{K_{j'}}P\left(y_{ij'}=c_b^{(j')}\mid y_{ij}=c_a^{(j)}\right)\\
&\quad{}\times\log P\left(y_{ij'}=c_b^{(j')}\mid y_{ij}=c_a^{(j)}\right),
\end{aligned}
\end{equation}
where zero-probability terms are treated as zero. The alternative weight is then computed as
\begin{equation}
\gamma_{j,a,\mathrm{ent}}^{(j')}=1-\frac{H_{j,a}^{(j')}}{\log K_{j'}}.
\end{equation}
It approaches one when the conditional distribution concentrates on a single source class and becomes zero when the distribution is uniform. We substitute this weight for $\gamma_{j,a}^{(j')}$ while keeping its normalization and all other training and evaluation settings unchanged.
\begin{table}[H]
\centering
\caption{Comparison of support-based and conditional-entropy selectivity weights. Entries give the mean and standard deviation over the ten folds (variance divisor 10). Higher is better. No difference on either metric is statistically significant under a paired $t$-test at the 0.05 level.}
\label{tab:entropy_selectivity}
\small
\resizebox{\columnwidth}{!}{%
\begin{tabular}{lcccc}
\hline\hline
Dataset & \multicolumn{2}{c}{WD-BAcc $\uparrow$} & \multicolumn{2}{c}{MinWCRec $\uparrow$} \\
 & Support & Entropy & Support & Entropy \\
\hline
Edm & .635$\pm$.161 & .624$\pm$.149 & .474$\pm$.212 & .440$\pm$.205 \\
Enb & .988$\pm$.014 & .981$\pm$.024 & .969$\pm$.030 & .949$\pm$.052 \\
BeLaE & .310$\pm$.036 & .312$\pm$.029 & .078$\pm$.070 & .072$\pm$.068 \\
Thyroid & .304$\pm$.041 & .302$\pm$.041 & .016$\pm$.032 & .016$\pm$.032 \\
CoIL2000 & .508$\pm$.007 & .508$\pm$.007 & .029$\pm$.036 & .029$\pm$.036 \\
Adult & .343$\pm$.016 & .343$\pm$.019 & .130$\pm$.027 & .130$\pm$.026 \\
\hline\hline
\end{tabular}}
\end{table}

As shown in Table~\ref{tab:entropy_selectivity}, the two definitions produce comparable WD-BAcc and MinWCRec, with no statistically significant difference on either metric across the six datasets. Thus, incorporating the full conditional frequency distribution does not materially change the empirical results. The original support-based definition is retained because it provides a simpler, conservative interpretation in terms of class-exclusion evidence while achieving comparable performance.

\subsection{Computational Complexity and Scalability}
Let $q$ denote the number of dimensions, $k$ the average number of classes per dimension, $t$ the embedding size, $d$ the input dimension, and $h$ the hidden width. The total computational complexity is
\begin{equation}
O\left(q(dh+ht+tk)+qkt+q^2k^2t\right).
\end{equation}
The first term accounts for the $q$ dimension-specific networks. The $qkt$ term accounts for operations on local prototypes, while $q^2k^2t$ reflects the cost of aggregating prototype references across pairs of dimensions and classes. {\Ours} stores approximately $qk$ prototypes, resulting in $O(qkt)$ additional memory. Thus, its prototype memory grows linearly with the number of dimensions, the average label-space size, and the embedding dimension. In typical MDC applications, $q$ remains moderate because the semantic dimensions associated with an object are limited, supporting practical scalability with respect to both dimensions and class spaces. In our experiments, all non-LLM models can be trained on a single NVIDIA RTX 3060 GPU.

\end{document}